\documentclass[10pt,letterpaper,twocolumn]{article}

\usepackage[T1]{fontenc}
\usepackage{lmodern}

\usepackage{amsmath}
\usepackage[letterpaper,left=.68in,right=.68in,top=.83in,bottom=.79in]{geometry}
\usepackage{graphicx}
\usepackage[font={small,sf,bf},labelsep=period,justification=raggedright,singlelinecheck=false]{caption}
\usepackage[hidelinks]{hyperref}

\renewenvironment{abstract}
  {\par\noindent\centerline{\bfseries Abstract}\smallskip\itshape}
  {\par\smallskip}

\hypersetup{
  pdftitle={3D Convolutional Neural Network Fusion Model for Lung Nodule Detection},
  pdfauthor={Yejin Chen, Wenxiu Shi, Peng Zhang, Wanshu Zhang, Zhihui Cao, Songzeng Fan}
}

\begin{document}

\title{\fontsize{14}{17}\selectfont\bfseries 3D Convolutional Neural Network Fusion Model for Lung Nodule Detection}
\author{Yejin Chen, Wenxiu Shi, Peng Zhang, Wanshu Zhang, Zhihui Cao, Songzeng Fan\\
  AI Lab, Huiying Medical Technology Co. Ltd.\\
  \texttt{chenyejin1991@gmail.com}}
\date{}
\maketitle
\thispagestyle{empty}

\begin{abstract}
Lung Cancer is one of the most common types of cancer worldwide. It is also one
of the deadliest types of cancer. However, research indicates that early
detection of lung cancer significantly improves chances of survival. Using
computed tomography(CT) scans of the human lungs, radiologists can detect
dangerous nodules in early stages. In this work, we proposed a novel lung
nodule detection fusion model based on 3D convolutional neural network. We
first extract lung area in lung CT scans and then use four state-of-art object
detectors including Retina, Retina U-net, Mask R-CNN, Faster R-CNN+ to detect
the location of potential lung nodules. After the predictions of the four
models, we fusing the results using proposed Group Prediction-box
Suppression(GPS), which is proved to be better performance than Non-Maximum
Suppression(NMS) in multiple models result fusion for 3D CNN based objective
detectors. The proposed model fusion architecture was validated on the public
dataset from Luna16 lung nodule detection challenge, the performance exceeds
the best result in published ranking board with a FROC score 0.9513.
Furthermore, Batch Normalization~\cite{ref4} and weight initialization of
convolution kernel by Xavier uniform~\cite{ref3} are used to obtain a good
result.

\end{abstract}

\section{Introduction}

Because of its high lethality rate, lung cancer is the most common cause of
cancer-related death in men and second most common in women~\cite{ref2}. The
detection of lung nodule, which is one of the precursors of lung cancer,
becomes a significant method to prevent lung cancer. At an early age, people
tried to combine genetic algorithms with artificial neural network (ANN) to
detect lung nodules~\cite{ref11}.However, the detection sensitivity of this
approach is not quite good. Furthermore, genetic algorithm requires a lot of
training time to get an accurate solution. Thanks to the great progress of
deep Convolutional Neural Network (CNN) in computer vision, we have
state-of-the-art object detectors and these detectors have their own
advantages and disadvantages. In order to overcome their disadvantages to
increase detection performance, in this paper, we mainly propose a new model
fusion approach to fuse the prediction results of four advanced object
detectors: Retina Net, Faster R-CNN+, Mask R-CNN, Retina U-Net.

\begin{figure}[t]
  \centering
  \includegraphics[width=.96\columnwidth]{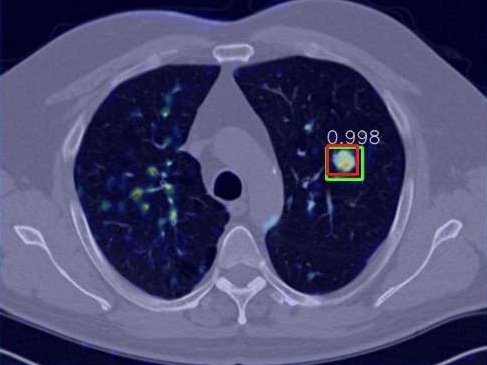}
  \caption{Example predictions of lung nodule in CT scan. The red bounding box outside the
  highlight heat-map area represents for ground-truth, the green one represents for
  predicted lung nodules.}
  \label{fig:example}
\end{figure}

The above CNN based object detect structure are widely used in non-medical
domain object detection task, being able to predict the bounding box for
object and they are already proved to be able to get good performance under
several scenarios such as ADAS, pedestrian detection, video surveillance and
so on. To improve the accuracy of nodule detection in CT scans, we apply such
object detectors to obtain the locations of potential lung nodule and use
multiple model fusion algorithm to improve the detection accuracy.

\begin{figure*}[t]
  \centering
  \includegraphics[width=.84\textwidth,height=.60\textwidth]{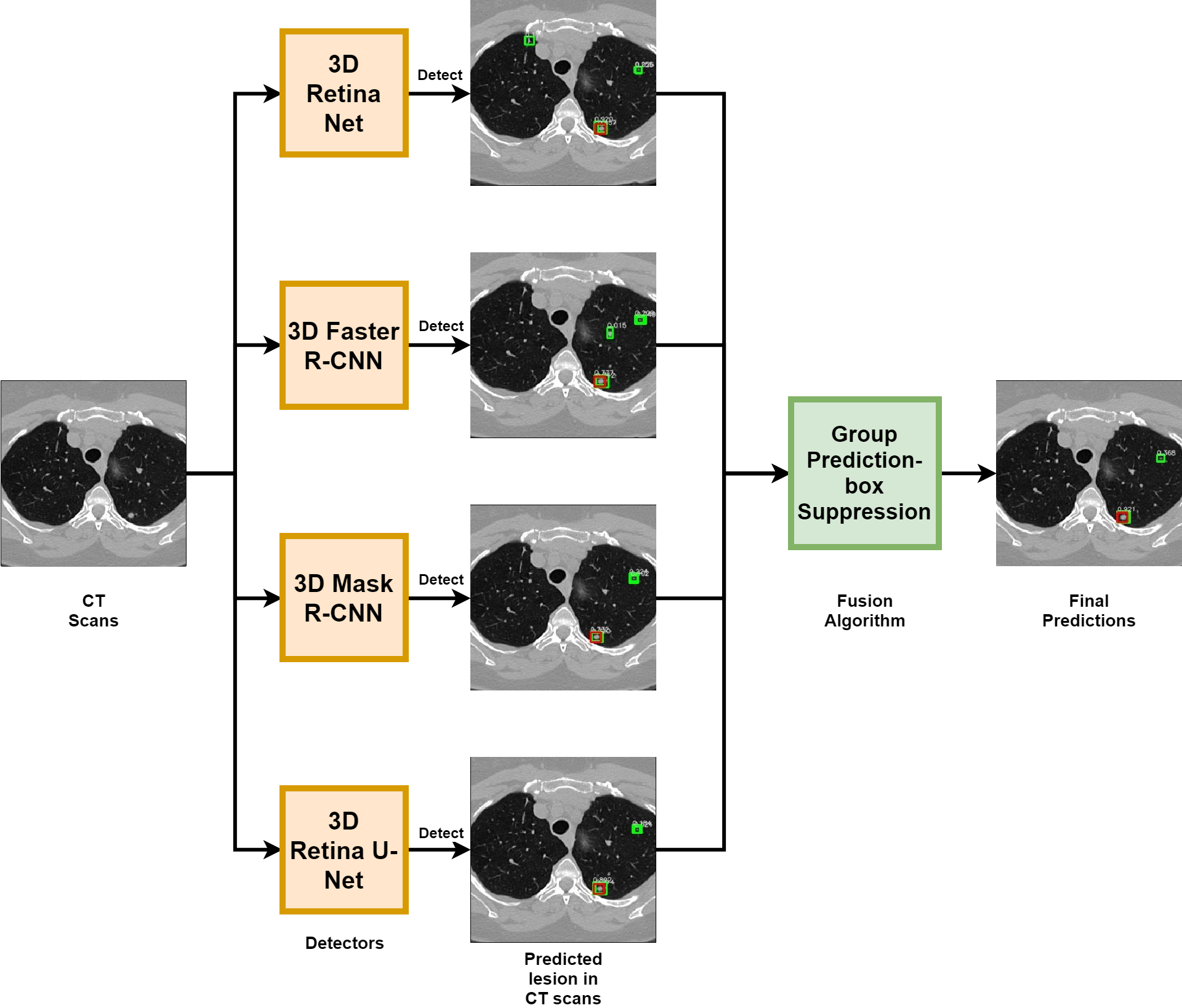}
  \caption{The flowchart of nodules detection and models fusion.}
  \label{fig:architecture}
\end{figure*}

In order to verify the superiority of our model, we applied it on the Luna
data set. Luna is a subset of \emph{the Lung Image Database Consortium image
collection (LIDC-IDRI)} which includes diagnostic and lung cancer screening
thoracic CT scans with marked-up annotated lesions~\cite{ref1}. Different from
LIDC-IDRI data set, Luna excludes scans with a slice thickness greater than
2.5~mm.

This paper makes the following contributions:
\begin{enumerate}
  \item Proposed a fusion model using four state-of-art object detectors for
    lung nodule detection.
  \item Using Group Prediction-box Suppression to consolidate results from
    the detectors. The fused model has significant performance on the luna
    dataset, better than the 1st ranking of the leading board in the Luna16
    lung nodule detection challenge .
\end{enumerate}

\section{Related work}

To our knowledge, there are several trials of applying deep learning
technology in medical image detection, especially in pulmonary nodule
detection. Zhu et al employ Faster R-CNN on chest CT scan to generate
candidate nodules region~\cite{ref13}.

The above detectors have acceptable performance on nodule detection, in order
to improve their performance even further, ensemble learning and fusion is
adopting. Zhou has proved that as the number of integrated detector increases,
the integrated error rate will decrease~\cite{ref12}. Based on this
theoretical basis, many studies have made noticeable progress. Lee et al
proposed a classifier ensemble construction and its performance exceeding
that of either of the individual steps~\cite{ref6}.

\section{Method}

\subsection{Data Preprocess}

\begin{figure}[t]
  \centering
  \includegraphics[width=.84\columnwidth]{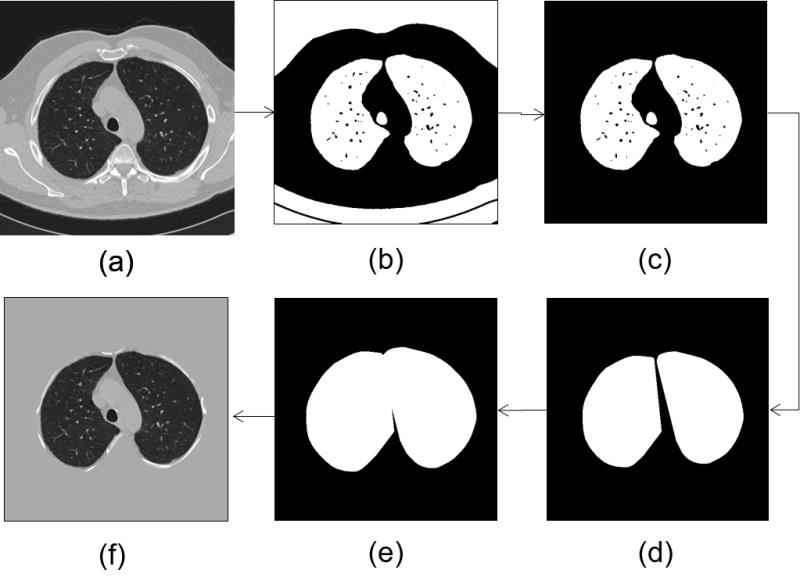}
  \caption{The procedure of lung area extraction in CT scans.}
  \label{fig:lung-extraction}
\end{figure}

In order to avoid the effects of non-lung parts, traditional methods are used to get the lung
area. The procedure of lung area extraction in CT scans as shown in
Figure~\ref{fig:lung-extraction}. At First, threshold segmentation is used to get the mask
where pixel values are less than \(-600\)HU and retain regions that meet the requirements
based on size and eccentricity. After that, convex hull and dilation are utilized to keep
useful information. As the lung area is calculated, CT scans' pixels for non-lung regions are
set to 0.

For the reason that most of the spacing in CT scans are not the same, in order to reduce the
effects of the different sampling interval, images are resampled to the same voxel spacing as
[0.7mm, 0.7mm, 1.25mm]. Then, all the pixel in CT image is clipping to [-1200, 600] for
doctors usually set window width and window level as this range in clinical. To balance the
pixel values and avoid the impact of different contrast values between CT scans, each of the
image X is calculated by subtracting X and dividing X, where X is the mean intensity of X and
X is the standard deviation of X. Finally, a 128*128*64 cube randomly crop out from a
156*156*96 cube which centered on nodule coordinates.

\subsection{Lung Nodule Detection}

Two methodologies are applied for generating object-level or bounding-box level predictions
from coarse representations: One-Stage detectors, where category-specific classification is
performed immediately on the coarse representations, and Two-stage detectors, where first
objects are discriminated from background irrespective of class, accompanied by bounding box
regression to generate region proposals of variable sizes and then proposals are resampled to
a fixed-sized grid to ensure scale-invariance for categorization. Object detection in medical
images is challenging due to small objects, large images, and limited training data. We tackle
this problem by combining state-of-art object detection neural framework in the non-medical
domain including faster R-CNN+, Mask R-CNN, Retina Net, Retina U-Net, with multi-scale
training and testing strategy. The specification of each object detector are as followed:

\begin{enumerate}
  \item \textbf{Retina Net.} Retina Net is based on feature pyramid networks
    (FPN)~\cite{ref8}. It's a powerful one-stage detector and the category imbalance caused by
    the excess background is solved by the last focal loss.

  \item \textbf{Faster R-CNN+.} Faster R-CNN is a two-stage object detection network and it
    depends on region proposal algorithms to generate high-quality region
    proposals~\cite{ref9}. The addition of Region Proposal Network (RPN) makes the Fast R-CNN
    perform well in object detection. In this work, we use RoIAlign operation which is proved
    to be better performance rather than RoIPooling operation.

  \item \textbf{Mask R-CNN.} Mask R-CNN is an extension of Faster R-CNN. For each proposal box
    of Faster R-CNN, Fully Convolutional Networks (FCN) is used for semantic segmentation, and
    the segmentation task is simultaneously performed with the positioning and classification
    tasks.

  \item \textbf{Retina U-Net.} Retina U-Net fuse the U-Net and RetinaNet which we have
    mentioned above. Retina U-Net is a two-stage detector, therefore, it yields strong
    detection performance~\cite{ref5}. Retina U-Net also plays a part in the advantages of
    U-Net, it also has a good performance in the case of a small dataset.
\end{enumerate}

\begin{figure}[t]
  \centering
  \includegraphics[width=.96\columnwidth]{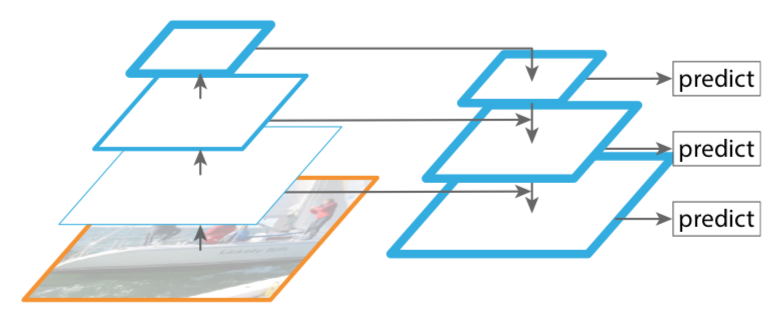}
  \caption{Feature Pyramid Network (FPN) based top-down backbone detection system builds high-
  level semantic feature maps at all scales, fast and more accurate.}
  \label{fig:fpn}
\end{figure}

As opposed to bottom-up backbones for feature extraction, we follow the argumentation of
feature pyramid networks~\cite{ref7} with the architecture illustrated in
Figure~\ref{fig:fpn}, where different scale of semantic features contributes for prediction.
This concept is adapted from state-of-art segmentation architectures as well as in one- and
two-stage object detectors in no medical domain. We use FPN backbone for feature extraction in
our lung nodule detect system, which consists of four state-of-art object detectors in
parallel including Retina Net, Faster R-CNN+, Mask R-CNN, Retina U-net. Example predictions of
lung nodule in CT scans resulted from our proposed detect system is shown in
Figure~\ref{fig:example}.

\subsection{Model Fusion}

In this work, we have introduced an efficient fusion model shown as in
Figure~\ref{fig:architecture}. The objective is to fuse multiple lung nodule location
predictions to provide a final improved detection result.

Multiple model predictions of the same CT scan result in a high amount of boxes (or cubes),
which need to be consolidated. In lung nodule detection, the final output would typically be
obtained by ranking confidence scores over all predictions.

For consolidation of predictions resulted from multiple object detection models, we propose
group prediction-box suppression (GPS), which is inspired by weighted box clustering
(WBC)~\cite{ref5}: Similar to the commonly used non-maximum suppression algorithm, GPS
clusters predictions to be consolidated according to an IoU threshold, but instead of
selecting the highest scoring box in the cluster, weighted averages \(Oc\) per coordinate and
a weighted confidence score \(Os\) per resulting box are computed. The specific calculation
formula of \(Os\) and \(Oc\) is as follows:
\begin{equation}
  Oc = \sum CiSiWi / \sum SiWi
  \label{eq:weighted-coordinate}
\end{equation}
\begin{equation}
  Os = \left(\sum SiWi\right) / \left((n-m)/n * W'\right)
  \label{eq:weighted-confidence}
\end{equation}

In the formula~\eqref{eq:weighted-coordinate}, \(i\) is the index of the model, \(C\) is the
weighted average coordinate of the box predicted by multiple models at a location and \(S\) is
the score of the weighted average coordinate. In the formula~\eqref{eq:weighted-confidence}
\(n\) represents the total number of the model, \(m\) represents the number of the model which
detect box at this position and the box meet the requirement of its IoU bigger than threshold
we prescribed. As for \(W\), it is the weight of the model. And weight is calculated by the
following formula (a is the area of the box predicted by the model, p is the density
coefficient of a normal distribution centered on the box predicted by the model)
\begin{equation}
  W = IoU * a * p
  \label{eq:model-weight}
\end{equation}

Further, the prior knowledge about the expected number of predictions at a position (number of
views from ensembling, test time augmentations and patch overlaps at the position) is used to
down-weight \(Os\) for views that did not contribute at least one box to the cluster:

\section{Experiments}

In this section, we evaluate the performance of our lung nodule detection system on the LUNA16
Challenge. In the LUNA16 challenge, performance is evaluated using the Free-Response Receiver
Operating Characteristic (FROC) analysis \cite{ref10}. The sensitivity is defined as the
fraction of detected true positives divided by the number of nodules. In the FROC curve,
sensitivity is plotted as a function of the average number of false positives per scan
(FPs/scan). The average FROC-score is defined as the average of the sensitivity at seven false
positive rates: 1/8, 1/4, 1/2, 1, 2, 4, and 8 FPs per scan.

\begin{figure}[t]
  \centering
  \includegraphics[width=.96\columnwidth]{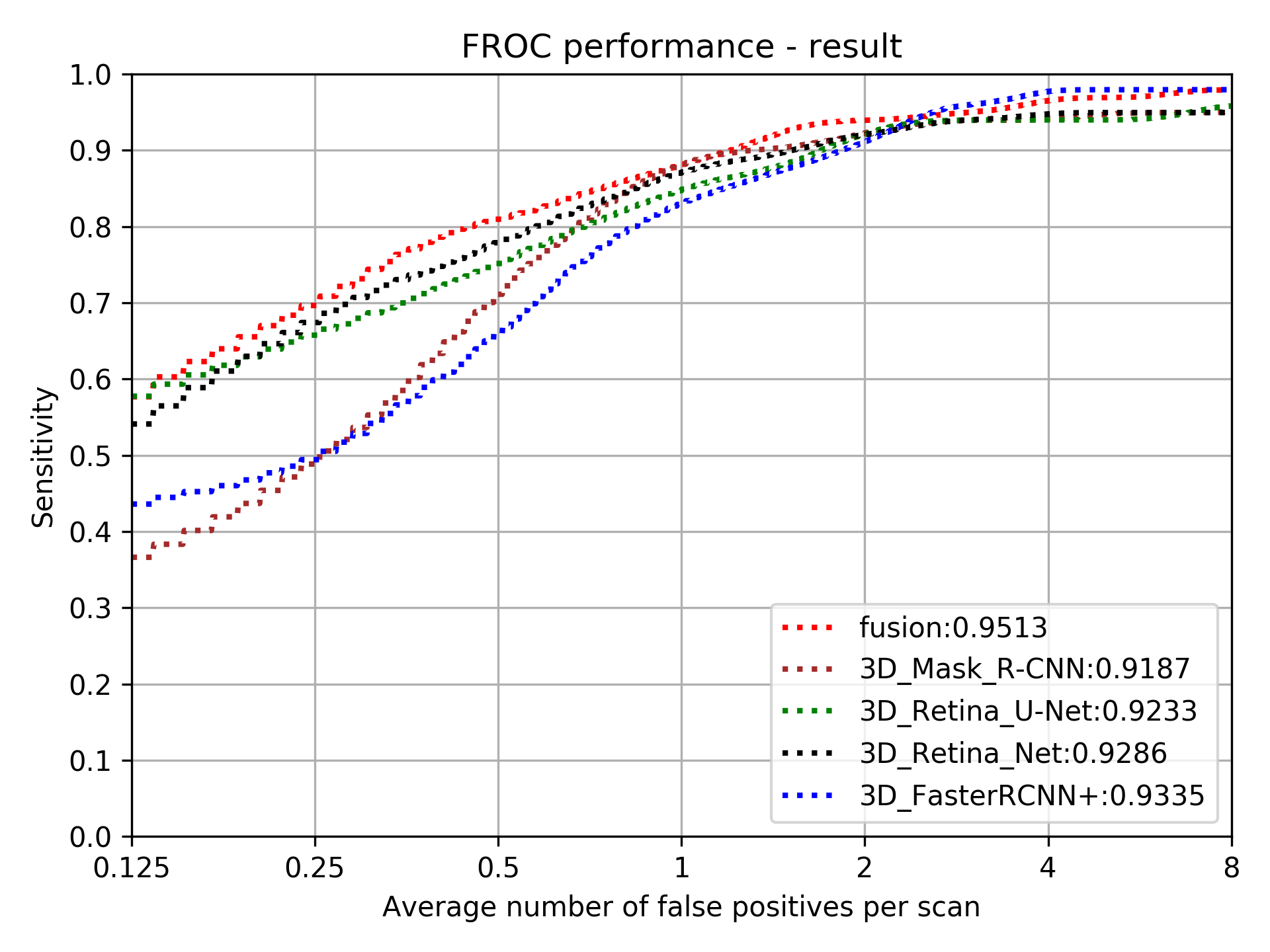}
  \caption{Sensitivity (Recall) rate with respect to false positives per scan.}
  \label{fig:froc}
\end{figure}

We conducted a experiment to evaluate the performance of proposed method via an an iterative
10-fold cross-validation strategy. Figure~\ref{fig:froc} demonstrates the FROC curve of our
experiment. The proposed fusion method (red curve) achieved a FROC score of 0.9513 without any
false positive nodule reduction stage, which is already reached the first ranking 0.951 in the
leading board of Luna16 Challenge resulted from false positive nodule reduction. It can be
found that the proposed method (yellow curve) achieved a high detection sensitivity of 90\% at
5 false positives per scan and 97\% at 8 false positive per scan.

The experiment is performed on a machine with four NVIDIA GTX 1080Ti GPUs, where network
training took average 24 hours. The deep learning training and evaluation environment is based
pytorch 0.4.1.

\section{Conclusion}

In this work, we propose a 3D convolutional neural network fusion model for lung nodule
detection. The predictions results from four state-of-art detectors is fused by group
prediction-box suppression to improve the sensitivity (recall) rate. The entire model is built
in three steps: 1) CT scans preprocessing. In this step, we extract only the lung area in
human lung CT scans for better training and prediction. 2) Training each detector to get
box-level predictions for lung nodules in CT scans using the following detectors: Retina Net,
Faster R-CNN+, Mask R-CNN, Retina U-Net. 3) We use the fusion algorithm, group prediction-box
suppression, to fuse the prediction results of each detector. In the experiment, we test our
fused model on publicly available Luna data set, the final prediction result shows that our
model is better than other lung nodule detection models in the Luna16 challenge leading board
with FROC score 0.9513, without doing false positive reduction. A promising future direction
will be adding the false positive reduction module to improve the performance. Also diagnosis
of benign and malignant lung nodules followed by the location detection, will be helpful for
clinic doctors.

\end{document}